\documentclass[10pt,twocolumn,letterpaper]{article}

\usepackage[pagenumbers]{cvpr} 

\usepackage{microtype}

\usepackage{cuted}    
\usepackage{currfile} 
\usepackage{caption}  
\usepackage{xspace}
\usepackage{placeins}
\usepackage{float}    
\newcommand{\method}{WorldTour\xspace}

\usepackage{colortbl}
\definecolor{tabfirst}{rgb}{1.0,0.70,0.70}
\definecolor{tabsecond}{rgb}{1.0,0.85,0.70}
\definecolor{tabthird}{rgb}{1.0,1.0,0.70}
\newcommand{\cfirst}{\cellcolor{tabfirst}}
\newcommand{\csecond}{\cellcolor{tabsecond}}
\newcommand{\cthird}{\cellcolor{tabthird}}
\newcommand{\topic}[1]{\vspace{1mm}\noindent{\textbf{#1}}}

\definecolor{cvprblue}{rgb}{0.21,0.49,0.74}
\usepackage[pagebackref,breaklinks,colorlinks,allcolors=cvprblue]{hyperref}

\def\confName{CVPR}
\def\confYear{2027}

\title{Tour the World Using Internet Photos} 

\author{
Laith Tahboub \quad Vinayak Gupta \quad Hadi Alzayer \quad Jia-Bin Huang \\
University of Maryland College Park \\
\vspace{1mm}
\url{https://tour-the-world.net/}
}

\begin{document}
\twocolumn[{%
\renewcommand\twocolumn[1][]{#1}%
\maketitle\vspace{-1em}
\centering
\includegraphics[width=\textwidth]{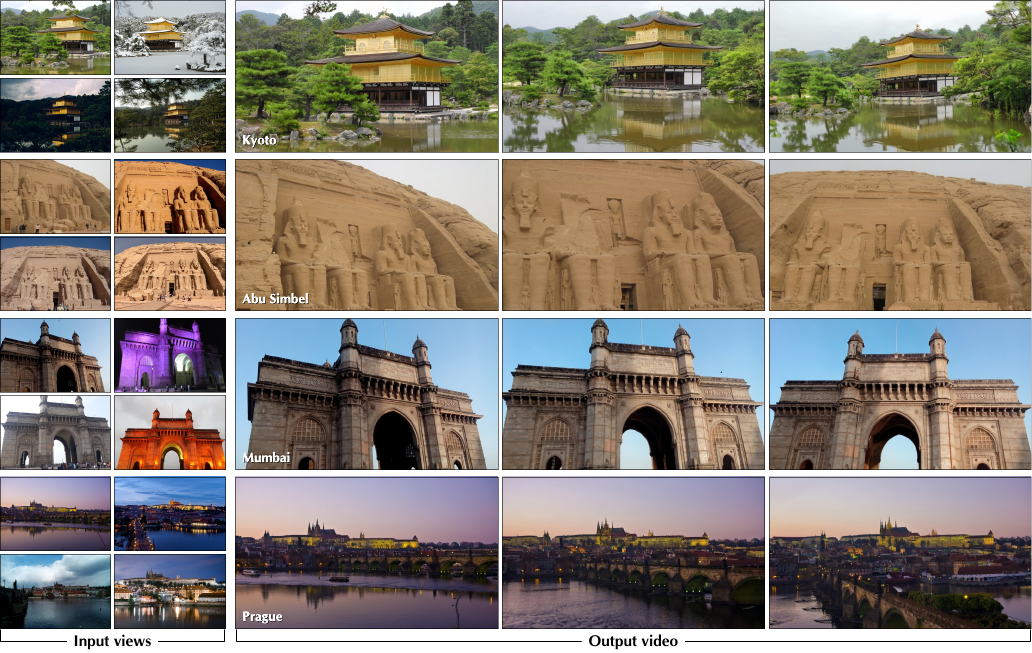}
\vspace{-6mm}
\captionof{figure}{
\textbf{\method} turns an unconstrained collection of Internet photos of a scene into camera-controlled videos.
Given a user-selected reference photo that specifies the target appearance, it generates high-fidelity, temporally coherent flythroughs of the scene.
The supplementary material includes many more video results on unseen scenes.
}
\vspace{5mm}
\label{fig:teaser}
}]
\maketitle
\begin{abstract}
Rendering smooth flythroughs from a few Internet photos is hard: the photos cover the scene sparsely and vary in lighting, weather, and transient content.
Reconstruction methods are faithful to the observed views but require dense view coverage, while generative models produce sharp frames but can hallucinate.
We present \textbf{\method}, a method that generates long, camera-controlled videos in the appearance of a chosen reference photo, without per-scene optimization.
We fine-tune a pretrained video world model to condition on the reference photo, the supporting photos, and its own generated frames, using both point-cloud projections and a spatial memory.
The model takes scene structure from all photos, appearance from the reference, and temporal continuity from the generated frames.
To learn these roles, we train on multiview captures, editing the supporting photos to vary lighting, weather, season, and transient objects while keeping the reference and target video unchanged.
On MegaScenes, \method produces coherent flythroughs, including full 360$^{\circ}$ orbits.
On both the NeRF-OSR and Wild DL3DV datasets, \method achieves favorable results compared with state-of-the-art methods.
\end{abstract}

\section{Introduction}
\label{sec:intro}

Internet photos offer glimpses of places we may never visit.
But browsing disconnected images cannot recreate the immersive experience of moving through a scene.
Services like Google Street View~\cite{anguelov2010streetview} enable continuous virtual exploration, but they rely on dedicated 360$^{\circ}$ capture systems, usually mounted on vehicles.
As a result, many landmarks, trails, and remote sites remain uncovered. 
We aim to let people explore such places just as freely from only a handful of unconstrained Internet photos. 
These photos are sparse, vary in lighting, weather, and season, and often contain transient objects such as people and vehicles.

\begin{figure}[t]
    \centering
    \includegraphics[width=\linewidth,trim=5pt 0 0 0,clip]{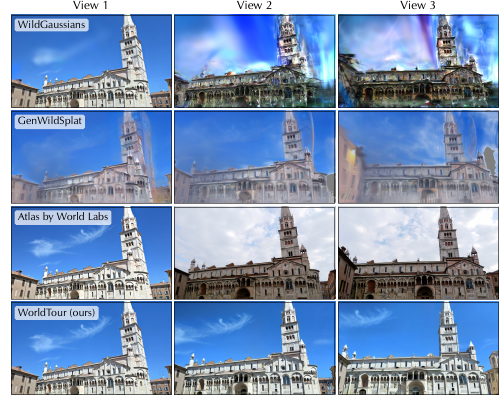}
\caption{\textbf{Limitations of prior work.} Given four Internet photos of the Modena Cathedral, none of the three prior methods shown renders a consistent, high-quality flythrough. WildGaussians~\cite{kulhanek2024wildgaussians}, an optimization-based method, cannot recover the scene's structure from so few inputs. Feed-forward methods such as GenWildSplat~\cite{gupta2026genwildsplat} better capture the scene's identity and appearance but render blurry views with disocclusion holes. World models such as Atlas from World Labs~\cite{worldlabs2026atlas} render sharp views but drift between the appearances of the input photos. \method (bottom row) renders sharp views in a single, consistent appearance.}
%
    \label{fig:intro}
    \vspace{-4mm}
\end{figure}

Existing methods each address only part of this problem. 
\emph{Optimization-based methods} fit a 3D scene representation to the input photos and render it from new viewpoints~\cite{mildenhall2020nerf,kerbl20233dgs}. 
Extensions to unconstrained collections model appearance changes and transient occluders~\cite{martinbrualla2021nerfw,chen2022hanerf,zhang2024gsw,kulhanek2024wildgaussians,alzayer2025gmr}, but they still require many overlapping views and costly per-scene optimization. 
\emph{Feed-forward methods} relax both requirements by predicting a scene representation directly from a few images~\cite{charatan2024pixelsplat,chen2024mvsplat,jiang2025anysplat,gupta2026genwildsplat,zhang2026wildsplat}. 
Their speed and sparse-input capability, however, come at a cost: in unobserved regions, they predict incomplete or incorrect geometry, so renderings along long camera paths show blur and disocclusion holes. 
\emph{Generative models} can complete these regions with learned visual priors over scene structure and appearance~\cite{gao2024cat3d,yu2024viewcrafter,zhou2025seva,ren2025gen3c,shen2026lyra2}, but they typically take a single image or assume that all inputs share one appearance. 
Given unconstrained photos, they can therefore mix incompatible lighting and scene content into the generated video. 
Figure~\ref{fig:intro} illustrates these failures, from incomplete reconstructions to appearance drift in generated worlds~\cite{worldlabs2026atlas}.

\begin{figure*}[t]
\centering
\includegraphics[width=\textwidth]{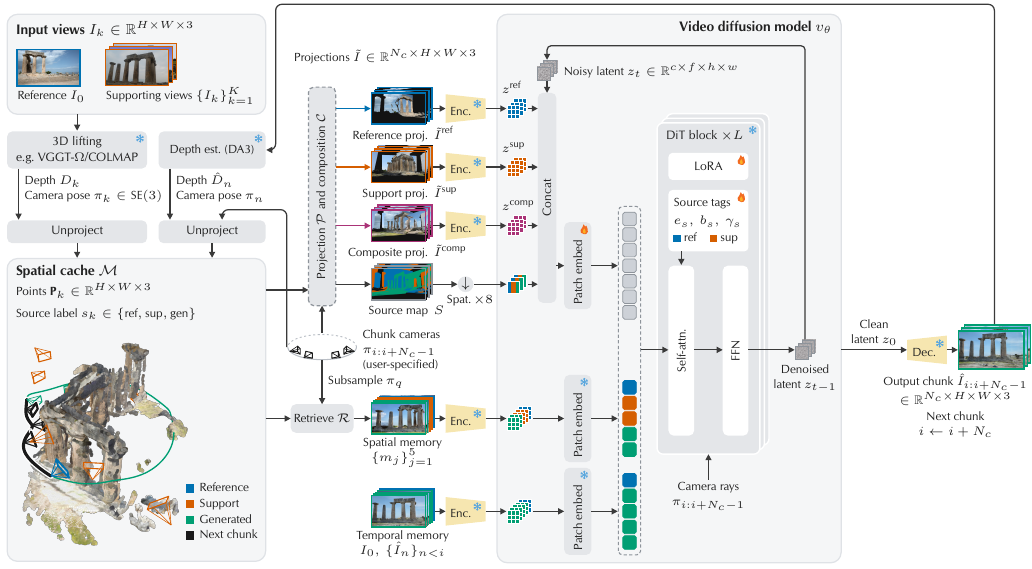}
\caption{\textbf{Overview of \method.}
    We take a reference photo $I_0$ that specifies the video appearance and supporting photos $\{I_k\}_{k=1}^{K}$ that provide additional geometry.
    \emph{3D lifting.} 
    We estimate depths $D_k$ and camera poses $\pi_k$ for the photos unproject them into source-labeled point clouds $\mathbf{P}_k$, and initialize the spatial cache $\mathcal{M}$ with them.
    \emph{Projection and composition.} For each chunk of the user-specified trajectory ($N_c$ frames starting at frame $i$), we use the depth-aware projection $\mathcal{P}$ to render the reference, the supporting photos, and the last generated frame into the chunk cameras $\pi_{i:i+N_c-1}$.
    We keep the Reference and Support projections $\tilde I^{\mathrm{ref}}$ and $\tilde I^{\mathrm{sup}}$ separate because unconstrained photos disagree in appearance. 
    We then form the Composite projection $\tilde I^{\mathrm{comp}}$ with composition $\mathcal{C}$: we fill holes in the Last-frame projection first from the Reference projection and then from the Support projection (Fig.~\ref{fig:projection_composition}). 
    Finally, we compute a source map $S$ that records the source of each pixel and the pixels where the projections disagree in depth.
    \emph{Conditioning.} We encode each projection separately with the frozen encoder $\mathcal{E}$ and concatenate the projection latents, coverage masks, and $S$ with the noisy latent $z_t$. The Composite projection reuses Lyra~2.0's last-frame input slot, and the other projections enter through added channels.
    \emph{Memory.} For spatial memory, we query the cache with three cameras $\pi_q$ and retrieve five cached views, always including the reference. For temporal memory, we use $I_0$ and the last 76 generated frames. In the self-attention of each diffusion transformer (DiT) block, we add learned source tags $e_s$, value offsets $b_s$, and attention gains $\gamma_s$ to distinguish reference and supporting-photo tokens from untagged generated tokens.
    \emph{Denoising and memory update.} We denoise $z_t$ to $z_0$ in 35 steps with a stack of $L$ DiT blocks with frozen weights and trained low-rank adapters (LoRA) and decode the chunk $\hat I_{i:i+N_c-1}$ with the decoder $\mathcal{D}$. We then add every eighth generated frame to $\mathcal{M}$, together with its Depth Anything 3 (DA3)~\cite{lin2026da3} depth $\hat D_n$ and known camera $\pi_n$, so that later chunks can retrieve it.
    Snowflakes mark frozen modules, and flames mark trained ones.}
\label{fig:method}
\end{figure*}

In this paper, we introduce \textbf{\method}, a method that generates long, camera-controlled videos from a few unconstrained photos while preserving the appearance of a chosen reference photo (Fig.~\ref{fig:teaser}). 
Our key insight is to give each observation a distinct role: the reference determines appearance, the supporting photos reveal additional scene structure, and the generated frames maintain temporal continuity. 
We keep these roles separate through role-specific point-cloud projections and a spatial memory that records the source of each entry (Fig.~\ref{fig:method}). 
Learning these roles requires appearance-inconsistent input photos paired with consistent target videos. 
Existing video datasets lack such pairs, so we build Wild DL3DV by editing DL3DV multiview captures~\cite{ling2024dl3dv} to match the capture variations we measure in MegaScenes collections~\cite{tung2024megascenes}.
On MegaScenes, \method produces coherent flythroughs and full orbits, and, in a user study, it achieves an 83\% overall preference rate against Lyra~2.0~\cite{shen2026lyra2}. 
Our method also performs well on NeRF-OSR~\cite{rudnev2022nerfosr} and Wild DL3DV.

Our contributions are as follows:
\begin{itemize}
\item \textbf{Source-aware spatial memory} that adds the input photos to memory and distinguishes reference, supporting, and generated entries during retrieval and attention.
\item \textbf{Role-specific point-cloud conditioning} that separates appearance guidance from the reference, geometry from the supporting photos, and temporal continuity from the generated frames. A Composite projection fills the regions that the last generated frame does not cover with content from the photos.
\item \textbf{Wild DL3DV}, a training set and benchmark that pairs edited supporting photos with an unchanged reference photo and target video, with edits calibrated to the capture variations of real Internet collections.
\end{itemize}

\section{Related Work}
\label{sec:related}

\topic{Optimization-based reconstruction in the wild.} 
Internet photos have long been used to explore famous places in 3D~\cite{snavely2006phototourism,agarwal2009rome,schoenberger2016sfm} and to re-render them under new capture conditions~\cite{meshry2019nrw,li2020crowdsampling}. 
Neural radiance fields~\cite{mildenhall2020nerf} and 3D Gaussian Splatting~\cite{kerbl20233dgs} produce photorealistic reconstructions but assume a static scene under fixed lighting. 
In-the-wild variants therefore learn a per-photo appearance embedding and model transient content separately to explain away inconsistencies~\cite{martinbrualla2021nerfw,kulhanek2024wildgaussians,zhang2024gsw,dahmani2024swag,wang2024wegs,xu2024splatfactow,li2025msgs,li2026sparsegsw}, or transfer the appearance of a given photo to new views~\cite{chen2022hanerf,yang2023crnerf}. 
Others suppress transient objects with robust losses, uncertainty estimates, or static--transient decompositions~\cite{sabour2023robustnerf,ren2024nerfonthego,shih2024modeling,sabour2025spotlesssplats,wang2025desplat}.

These methods share our goal of rendering a place in the appearance of one of its photos, but they optimize each collection separately and require many overlapping photos. 
In contrast, \method builds on a pretrained video model, so it requires no per-scene optimization and can complete regions that few or no photos observe.

\topic{Reconstruction from sparse inputs.} 
With few input views, many scenes explain the observations equally well. 
Per-scene optimization reduces this ambiguity by regularizing unobserved views~\cite{jain2021dietnerf,niemeyer2022regnerf} or by enforcing depth rankings~\cite{wang2023sparsenerf}. 
Feed-forward models instead learn priors across scenes and predict radiance fields~\cite{yu2021pixelnerf,wang2021ibrnet,chen2021mvsnerf} or 3D Gaussians~\cite{charatan2024pixelsplat,chen2024mvsplat,zhang2024gslrm,xu2025depthsplat} from a few posed images in a single forward pass. 
Recent models remove the need for known cameras~\cite{smart2024splatt3r,ye2024noposplat,jiang2025anysplat} or handle photos with differing appearances~\cite{gupta2026genwildsplat,zhang2026wildsplat,fujimura2026wildsplatter,furutani2026wild3r}.

Like feed-forward models, \method does not require per-scene optimization, and like the most recent ones, it accepts photos whose appearances disagree. 
A reconstruction, however, can reproduce only what the photos observe, so disoccluded regions appear as holes, floaters, or blur. 
\method instead generates video frames directly, completing unobserved regions with plausible content while respecting the structure observed in the input photos.

\topic{Generative novel view synthesis.} 
Diffusion models sample plausible content for unseen regions rather than averaging over the possibilities. 
Pose-conditioned diffusion models synthesize novel views of objects and scenes~\cite{watson2023diffusion,liu2023zero123,chan2023genvs,sargent2024zeronvs,tung2024megascenes,watson2025fourdim}, and multiview diffusion models generate many consistent views from any number of inputs~\cite{gao2024cat3d,zhou2025seva}. 
Their samples can also supervise reconstruction by providing additional views~\cite{wu2024reconfusion,liu2026reconx}, fixing artifacts in underconstrained renderings~\cite{wu2025difix3d}, or self-distilling a video model into a 3D representation~\cite{bahmani2026lyra}. 
A related line of work reconciles inconsistent inputs. 
Relighting models adjust single images or videos~\cite{jin2024neural_gaffer,zhang2025iclight,liang2025diffusionrenderer,he2025unirelight}, make captures consistent before reconstruction~\cite{zhao2024illuminerf}, or match object photos to a reference~\cite{alzayer2025gmr,alzayer2025coupleddiffusion}. 
Other methods harmonize the inputs~\cite{trevithick2025simvs,cao2025universe,shin2026chroma} or model appearance variation in Internet collections~\cite{alper2025wildcat3d}.%

These works show that generative priors can both complete missing content and reconcile inconsistent observations. 
\method relies on both abilities and, like SimVS~\cite{trevithick2025simvs}, learns from simulated capture variations. 
Unlike these methods, however, it assumes neither consistent inputs nor pre-harmonized inputs. 
Instead, it directly generates long, camera-controlled videos and keeps the reference appearance, the supporting geometry, and the generated history as separate inputs.

\topic{Camera-controlled video generation.} 
Large video models~\cite{wan2025wan} learn how scenes change under camera motion and thus serve as strong priors for view synthesis. 
They can be conditioned directly on camera poses~\cite{wang2024motionctrl,he2025cameractrl,bahmani2025vd3d,bahmani2025ac3d} or, for more precise anchoring of the generated content, on warped images and point-cloud projections~\cite{seo2024genwarp,yu2024viewcrafter,ren2025gen3c}.
Related models re-render a video along a new camera path~\cite{yu2025trajectorycrafter,bai2025recammaster}, interpolate between unposed Internet photos~\cite{chou2025kfcw}, or ground generation in geo-registered imagery~\cite{chou2026cityrag,seo2026swm}. 
Because a video model processes only a short temporal window, long trajectories require autoregressive generation~\cite{chen2024diffusionforcing,song2025historyguidance,huang2025selfforcing,li2026svi} and memory. 
Retrieved past frames~\cite{xiao2025worldmem,li2025vmem,yu2025contextasmemory} or persistent 3D maps~\cite{huang2025voyager,wu2025spmem,lv2026octworld} let a model revisit regions it generated long before.

\method's video generator builds on Lyra~2.0~\cite{shen2026lyra2}, the successor to Lyra~\cite{bahmani2026lyra}. 
Lyra~2.0 generates long videos from a single image using per-frame geometry, spatio-temporal memory, and self-augmented training. 
We keep its chunked generator and memory retrieval. 
Like other memory-based models, however, it fills its memory with a single image and the frames generated from it, so all entries share \emph{one} appearance. 
Unconstrained photos, in contrast, are inconsistent with one another and with the generated frames. 
\method therefore separates the reference and supporting photos in the point-cloud conditioning, adds both to the memory, and distinguishes the three sources during retrieval and attention. 
Training on synthetic capture variations teaches it to preserve the reference appearance.

\section{Method}
\label{sec:method}

\subsection{Preliminaries}
We start from a camera-controlled video model that synthesizes frames along a target camera trajectory.
To anchor the scene content in new views, such a model can condition on projections of a point cloud built from an image, its estimated depth, and its camera~\cite{yu2024viewcrafter,ren2025gen3c}.
Lyra~2.0~\cite{shen2026lyra2} extends this idea to long videos: it stores per-frame geometry for spatial-memory retrieval and projects only the latest generated frame, so depth errors do not accumulate in a global point cloud.
We build upon this framework and adapt it from a single input image to multiple input photos with inconsistent appearances.

\subsection{Problem Formulation and Overview}
We take as input a reference photo $I_0$, supporting photos $\{I_k\}_{k=1}^{K}$, and a camera trajectory $\{\pi_n\}_{n=0}^{F-1}$ that starts at the reference viewpoint. 
Our goal is to generate a video $\{\hat I_n\}_{n=0}^{F-1}$ that follows the trajectory, reproduces the scene content observed in the photos, and preserves the reference appearance. 
Figure~\ref{fig:method} summarizes our three-part pipeline. 
First, we seed the spatial memory with the input photos and keep reference, supporting, and generated observations distinct in both the projected conditioning and the memory (Sec.~\ref{sec:multi_source}). 
Second, we train on edited multiview captures so that the model learns to reconcile the photos' differing appearances (Sec.~\ref{sec:wild_training}). 
Third, we generate long videos chunk by chunk while growing the memory (Sec.~\ref{sec:sampling}).

\subsection{Multi-Source Spatial Conditioning}
\label{sec:multi_source}
A simple way to use all observations would be to merge the reference, the supporting photos, and the generated frames into a single point cloud. 
However, such a merged point cloud would carry the supporting photos' appearance changes and accumulated generation errors into the video. 
We therefore keep the three sources separate in both the memory and the projections, as we describe next.

\topic{Source-aware spatial memory.} 
To keep the photos available throughout generation, we add them all to the spatial memory.
We first estimate the depth $D_k$ and camera $\pi_k$ of each input photo (Sec.~\ref{sec:sampling}) and unproject the photo into a colored point cloud $\mathbf P_k$. 
We then store each entry in a cache $\mathcal M$ together with its geometry and a source label $s_k\in\{\mathrm{ref},\mathrm{sup},\mathrm{gen}\}$. 
Before generating each chunk, we query the cache with three evenly spaced query cameras and fill five memory slots in order: we always include the reference, then add the supporting photos that cover the most query pixels (at most two after the first chunk), and fill the remaining slots with generated frames selected by Lyra~2.0's greedy coverage rule. 
Unlike Lyra~2.0, whose memory starts with a single image, our memory retains the structure that the supporting photos observe.

\begin{figure}[t]
    \centering
    \includegraphics[width=\linewidth]{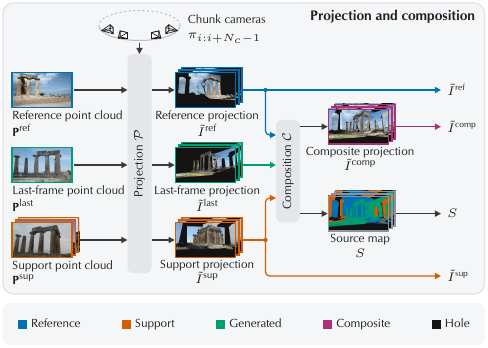}
\caption{\textbf{Projection and composition.} We project each source into the target cameras and fill holes in the Last-frame projection first from the Reference projection and then from the Support projection. The separate Reference and Support projections and the source map also condition the generation.}
    \label{fig:projection_composition}
\end{figure}

\topic{Role-specific projection and composition.} 
While the memory supplies context, the projections determine where content appears in each new view, so we project each source separately according to its role. 
Let $\mathbf P^{\mathrm{ref}}=\mathbf P_0$ be the reference point cloud, $\mathbf P^{\mathrm{sup}}=\bigcup_{k=1}^{K}\mathbf P_k$ the union of the supporting photos' point clouds, and $\mathbf P^{\mathrm{last}}$ the point cloud of the last generated frame (initially the reference). 
For each chunk of $N_c=80$ frames starting at frame $i$, we render each source into the chunk cameras $\pi_{i:i+N_c-1}$ with a depth-aware projection $\mathcal P$:
\begin{equation}
\label{eq:project}
\tilde I^u=\mathcal P\!\left(\mathbf P^u,\pi_{i:i+N_c-1}\right),\quad
u\in\{\mathrm{ref},\mathrm{last},\mathrm{sup}\}.
\end{equation}
We call $\tilde I^{\mathrm{ref}}$, $\tilde I^{\mathrm{last}}$, and $\tilde I^{\mathrm{sup}}$ the Reference, Last-frame, and Support projections. 
We render all supporting photos into the Support projection, whether or not retrieval selects them for the memory. 
Because the Last-frame projection maintains continuity with the previous chunk, we use it as the base and fill its holes first from the Reference projection and then from the Support projection (Fig.~\ref{fig:projection_composition}). 
Specifically, given coverage masks $V^u$, their complements $\bar V^u=1-V^u$, and the priority order $\mathrm{last}\prec\mathrm{ref}\prec\mathrm{sup}$, we compute the Composite projection with composition $\mathcal C$:
\begin{equation}
\label{eq:compose}
\tilde I^{\mathrm{comp}}=\textstyle\sum_u A^u\odot\tilde I^u,\quad
A^u=V^u\odot\textstyle\prod_{u'\prec u}\bar V^{u'},
\end{equation}
where $\odot$ denotes element-wise multiplication. Pixels that no source covers remain holes. 
The Composite projection, however, has one drawback: wherever the last frame covers a pixel, it hides the photographic evidence at that pixel. 
We therefore also provide the Reference and Support projections as separate inputs. 
Finally, we compute a source map $S$ that records the source that fills each pixel of the Composite projection and the pixels where the projections disagree in depth.

\topic{Video conditioning.} 
We next feed these projections to the video model. 
We encode the Reference, Support, and Composite projections separately with the frozen encoder $\mathcal{E}$ of the base video model. 
Before patch embedding, we concatenate the three latents, their coverage masks, and the source map with the noisy video latent along the channel dimension. 
To reuse the pretrained conditioning pathway, we place the Composite projection in Lyra~2.0's existing last-frame input slot and feed the Reference and Support projections through added input channels. 
The retrieved spatial memory, the temporal memory, and the camera rays provide the remaining context. 
During training, we update only the added conditioning parameters and low-rank adapters (LoRA)~\cite{hu2022lora} and keep the base video model, encoder, and decoder frozen.

\topic{Source cues.} 
The source map tells the model where each pixel of the Composite projection comes from, but attention over the memory tokens does not distinguish photos from generated frames. 
We therefore also tag the memory tokens by source; together with the source map, these learned tags form our source cues. 
For a reference or supporting-photo memory token $y$ with source $s$, we compute the query, key, and value in each DiT block as $q=W_Q(y+e_s)$, $k=W_K(y+e_s)$, and $v=W_V y+b_s$, where $e_s$ is a learned tag and $b_s$ a learned value offset. 
We also scale the attention logits for these keys by a learned per-head gain $\gamma_s$. 
We leave all other tokens, including those of generated frames, untagged, so they keep the original attention of the pretrained model.

%

\subsection{Training for In-the-Wild View Synthesis}
\label{sec:wild_training}
To use the photos correctly, the model must take structure from every photo but appearance only from the reference.
Existing multiview videos cannot teach this separation because all their frames share the same capture conditions, whereas Internet collections vary in lighting, weather, season, and transient content. 
We therefore construct \emph{Wild DL3DV} by editing the supporting photos of DL3DV~\cite{ling2024dl3dv} scenes while leaving the reference and target videos unchanged. 
To match real capture variation, we first measure it: we annotate 3,000 MegaScenes~\cite{tung2024megascenes} photos with Qwen3-VL~\cite{bai2025qwen3vl} and find that weather differs in 37\% of same-scene photo pairs taken at different times, and that people appear in 42\% of MegaScenes photos but in only 2\% of DL3DV views. 
We then calibrate the edit frequencies to these statistics and apply scene-compatible edits with Qwen image-editing models~\cite{wu2025qwenimage}; we call these edits \emph{wild edits}. 
To keep the edited photos geometrically valid, we use a verification step to reject edits that change permanent structure. 
We also mask inserted transient objects out of the projected geometry but keep their pixels in the memory images. Finally, we keep the training and test scenes disjoint.

\subsection{Generation Along Extended Trajectories}
\label{sec:sampling}
We generate videos along long trajectories chunk by chunk and grow the memory as we go. 
Before generation, we estimate the input geometry with VGGT-$\Omega$~\cite{wang2026vggtomega} and mask transient objects in the supporting photos, but not in the reference, with YOLOv8x-seg~\cite{jocher2023yolov8}. 
After each chunk, we add every eighth generated frame to the cache, together with its camera and DA3 depth~\cite{lin2026da3}, so that the model can retrieve these frames when the trajectory revisits a region.
\providecommand{\cmark}{\checkmark}
\providecommand{\xmark}{$\times$}
\providecommand{\na}{--}
\providecommand{\up}{$\uparrow$}
\providecommand{\down}{$\downarrow$}

\section{Experiments}
\label{sec:experiments}
We evaluate \method in three steps. 
First, because MegaScenes provides no ground-truth videos, we assess flythroughs from its real Internet photos with a user study. 
Second, we measure fidelity to ground truth on NeRF-OSR and Wild DL3DV. 
Finally, we ablate each component to validate our design choices.

\begin{figure}[b]
\centering
\includegraphics[width=\linewidth]{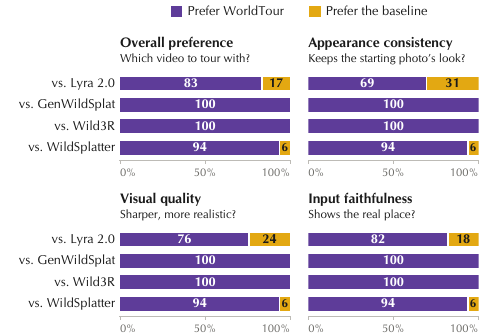}
\caption{\textbf{User study on MegaScenes.}
Preference rate for \method over each baseline on four criteria (24 raters; ties count as half a win).}
\label{fig:user_study}
\end{figure}

\subsection{Experimental Setup}
\label{sec:exp_setup}

\topic{Training details.} We initialize \method from pretrained Lyra~2.0~\cite{shen2026lyra2} and fine-tune it with LoRA (rank 32) on the Wild DL3DV training split (856 scenes; Sec.~\ref{sec:wild_training}). 
We train for 500 iterations with AdamW, using an effective batch size of 8 and learning rates of $5\times10^{-5}$ for LoRA, $3\times10^{-5}$ for the other trained layers, and $10^{-3}$ for the source tags. 
Training takes about 13 hours on four H200 GPUs.

\begin{figure*}[t]
\centering
\includegraphics[width=\linewidth]{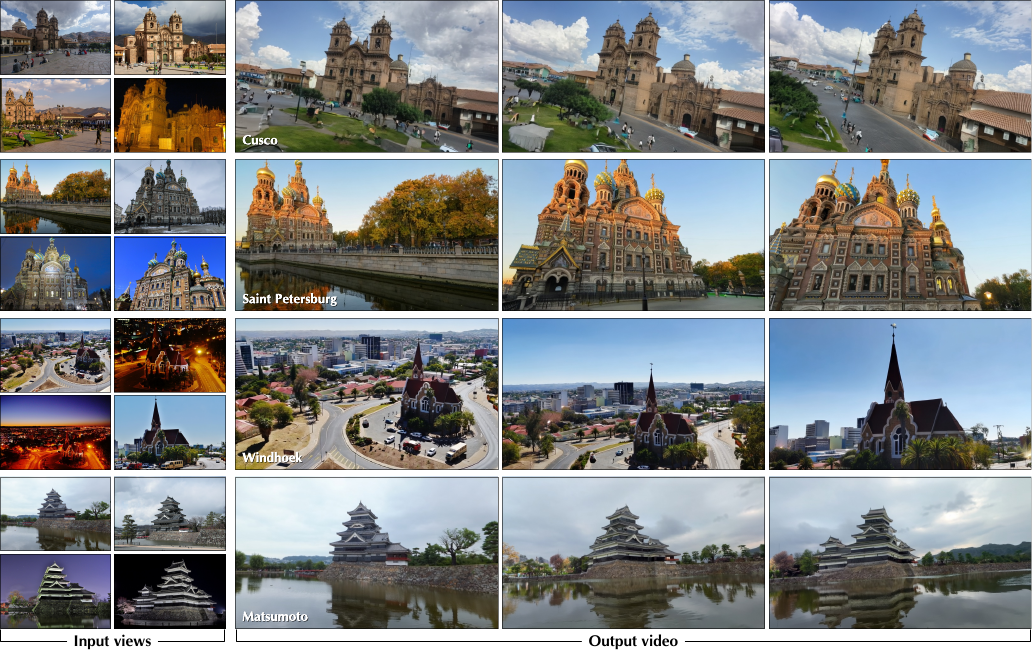}
\caption{\textbf{Additional results on MegaScenes.} \method renders consistent flythroughs across diverse scenes and camera trajectories.}
\label{fig:showcase}
\end{figure*}

\topic{Evaluation datasets.} 
We evaluate on real MegaScenes~\cite{tung2024megascenes} photos and on held-out views from NeRF-OSR~\cite{rudnev2022nerfosr} and Wild DL3DV. 
For the user study, we use 12 MegaScenes scenes with flythrough, orbit, or arc trajectories and 4--13 input photos per scene (median 6). 
For Wild DL3DV, we use 39 test scenes with four inputs each (one reference and three supporting photos with wild edits) and take the ground-truth target frames from the unedited capture.

\topic{Baselines and metrics.} 
We compare with four feed-forward reconstruction methods (AnySplat~\cite{jiang2025anysplat}, GenWildSplat~\cite{gupta2026genwildsplat}, Wild3R~\cite{furutani2026wild3r}, and WildSplatter~\cite{fujimura2026wildsplatter}) and with single-image Lyra~2.0~\cite{shen2026lyra2}, the base model of \method. 
On NeRF-OSR, we also compare with the generative view-synthesis methods SEVA~\cite{zhou2025seva} and ViewCrafter~\cite{yu2024viewcrafter}. 
For each reconstruction baseline, we use its own camera estimates and map the target cameras into its coordinate frame. 
To isolate the effect of our architecture, we also train a matched Lyra~2.0 baseline on Wild DL3DV with all photos in its memory (Tab.~\ref{tab:ablation}(c)); the supplementary material additionally reports cache-seeded Lyra~2.0 without fine-tuning. 
We show WildGaussians~\cite{kulhanek2024wildgaussians} and Atlas~\cite{worldlabs2026atlas} only in Fig.~\ref{fig:intro} because WildGaussians cannot recover structure from so few photos and Atlas is too costly to run at our scale. 
We cannot compare with SimVS~\cite{trevithick2025simvs}, WildCAT3D~\cite{alper2025wildcat3d}, KFC-W~\cite{chou2025kfcw}, or WildSplat~\cite{zhang2026wildsplat} because no public code is available.
We measure reconstruction fidelity with PSNR, SSIM, and LPIPS, multiview consistency with MEt3R~\cite{asim2025met3r}, and video quality with VBench~\cite{huang2024vbench}.

\begin{figure*}[t]
\centering
\includegraphics[width=\linewidth]{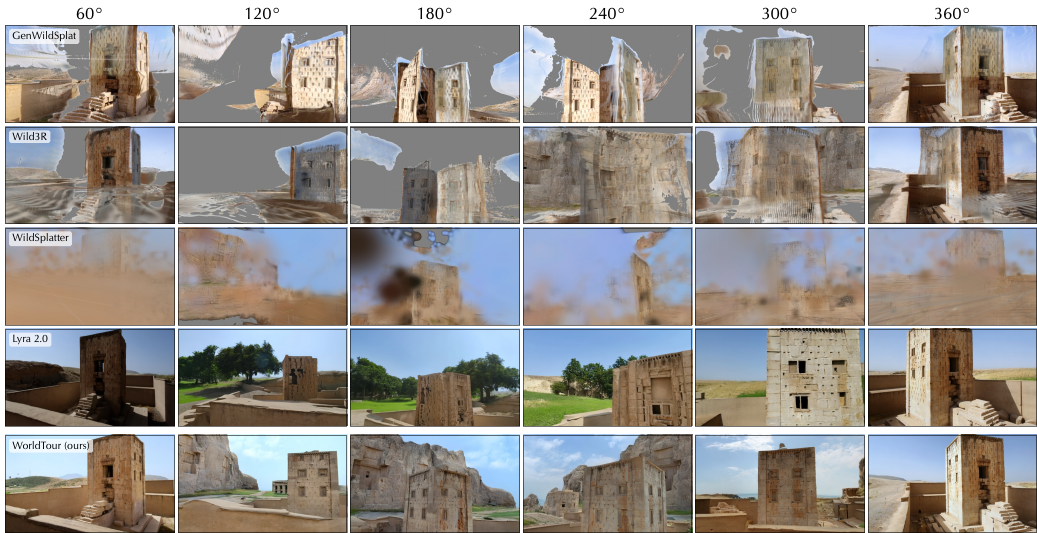}
\caption{\textbf{Full orbit from MegaScenes photos.} From six MegaScenes input photos, \method renders a full orbit around Ka'ba-ye Zartosht. Feed-forward reconstructions show disocclusion holes, floaters, and blur. Lyra~2.0 loses the scene's identity and hallucinates content that contradicts the photos. \method stays on the landmark, keeps the reference appearance, and returns to the reference viewpoint.}
%
\label{fig:exp_orbit}
\end{figure*}

\subsection{User Study}
\label{sec:user_study}
Because MegaScenes has no ground-truth videos, we evaluate it with a user study. 
We ask 24 raters to compare pairs of videos rendered along identical trajectories in the 12 MegaScenes scenes on four criteria: overall preference, appearance consistency, visual quality, and faithfulness to the input photos. 
This design yields 144 judgments per criterion against Lyra~2.0 and 48 against each feed-forward method. 
We hide the method names, randomize the order of the two videos in each pair, and allow ties, counting each tie as half a win for each method. 
\method wins 83\% of overall comparisons against Lyra~2.0, the strongest baseline, and 94--100\% against the feed-forward methods (Fig.~\ref{fig:user_study}). 
Against Lyra~2.0, it also wins 69\% on appearance consistency, 76\% on visual quality, and 82\% on input faithfulness. 
A two-sided binomial test with Holm correction shows that every preference rate is significantly above 50\% ($p<0.001$). 
Qualitatively, the full orbit in Fig.~\ref{fig:exp_orbit} shows that \method preserves scene identity across large viewpoint changes, and Fig.~\ref{fig:showcase} shows additional scenes.

\subsection{Benchmark Evaluation}
\topic{Evaluation on NeRF-OSR.} 
To test fidelity under real appearance changes, we evaluate on NeRF-OSR, whose context photos are taken on different dates. We follow WildSplatter's protocol~\cite{fujimura2026wildsplatter}, including its six scenes and splits, and use 2, 3, or 4 context photos. 
We use each context photo as the reference for four held-out views captured at the same time as that photo. We then render a camera path through these views with \method and score the frames that coincide with them. No method, including ours, is trained on NeRF-OSR.

\begin{table}[H]
\centering
\caption[Evaluation on NeRF-OSR]{%
    \textbf{Evaluation on NeRF-OSR} with 2, 3, and 4 context photos, averaged over six scenes under WildSplatter's protocol~\cite{fujimura2026wildsplatter}. We run every method ourselves on the same central crop and use WildSplatter's pose-free variant.
    Colors mark the
    {\setlength{\fboxsep}{0.5pt}%
    \colorbox{tabfirst}{best},
    \colorbox{tabsecond}{second-best}, and
    \colorbox{tabthird}{third-best}}
    results.%
}

\label{tab:nerfosr}
\footnotesize
\setlength{\tabcolsep}{1.8pt}
\providecommand{\up}{$\uparrow$}\providecommand{\down}{$\downarrow$}
\begin{tabular}{@{}l cc cc cc@{}}
\toprule
& \multicolumn{2}{c}{2 views} & \multicolumn{2}{c}{3 views} & \multicolumn{2}{c}{4 views} \\
\cmidrule(lr){2-3}\cmidrule(lr){4-5}\cmidrule(l){6-7}
Method & PSNR\up & LPIPS\down & PSNR\up & LPIPS\down & PSNR\up & LPIPS\down \\
\midrule
AnySplat~\cite{jiang2025anysplat} & 13.05 & 0.540 & 13.05 & 0.536 & 13.21 & 0.525 \\
Wild3R~\cite{furutani2026wild3r} & 13.98 & 0.524 & 14.76 & 0.489 & 15.15 & 0.476 \\
GenWildSplat~\cite{gupta2026genwildsplat} & 13.96 & 0.541 & 14.41 & 0.533 & 14.47 & 0.533 \\
WildSplatter~\cite{fujimura2026wildsplatter} & \csecond15.79 & \csecond0.401 & \csecond16.14 & \csecond0.405 & \csecond16.41 & \csecond0.398 \\
\midrule
Lyra~2.0~\cite{shen2026lyra2} & \cthird15.39 & \cthird0.404 & \cthird15.32 & \cthird0.411 & \cthird15.27 & \cthird0.415 \\
SEVA~\cite{zhou2025seva} & 11.59 & 0.549 & 11.84 & 0.517 & 12.01 & 0.506 \\
ViewCrafter~\cite{yu2024viewcrafter} & 13.47 & 0.558 & 12.94 & 0.576 & 13.08 & 0.578 \\
\midrule
\method{} & \cfirst16.11 & \cfirst0.368 & \cfirst16.33 & \cfirst0.359 & \cfirst16.56 & \cfirst0.354 \\
\bottomrule
\end{tabular}
\end{table}

\method achieves the best PSNR and LPIPS at every view count (Tab.~\ref{tab:nerfosr}), improving PSNR by 0.15--0.32\,dB and reducing LPIPS by 0.033--0.046 relative to WildSplatter, the strongest baseline.

\topic{Evaluation on Wild DL3DV.} We use Wild DL3DV to test whether a method recovers the original scene in the reference appearance when the supporting photos carry synthetic edits.

\begin{table}[H]
\centering
\caption{\textbf{Evaluation on Wild DL3DV} (39 test scenes). 
PSNR, SSIM, and LPIPS measure fidelity to ground truth, and MEt3R measures the consistency between frames eight apart. The VBench columns report subject consistency, imaging quality, and aesthetic quality. Colors as in Tab.~\ref{tab:nerfosr}.}
\label{tab:wdl}
\footnotesize
\setlength{\tabcolsep}{1.2pt}
\providecommand{\up}{$\uparrow$}\providecommand{\down}{$\downarrow$}
\begin{tabular}{@{}l ccc c ccc@{}}
\toprule
& & & & & \multicolumn{3}{c}{VBench} \\
\cmidrule(l){6-8}
Method & PSNR\up & SSIM\up & LPIPS\down & MEt3R\down & Subj.\up & Img.\up & Aes.\up \\
\midrule
AnySplat~\cite{jiang2025anysplat} & 13.83 & 0.330 & 0.640 & 0.336 & 0.764 & 0.625 & \cthird0.391 \\
GenWildSplat~\cite{gupta2026genwildsplat} & \cthird14.19 & 0.333 & 0.625 & 0.339 & 0.758 & 0.565 & 0.375 \\
Wild3R~\cite{furutani2026wild3r} & \cthird14.19 & 0.328 & \cthird0.621 & 0.323 & 0.777 & \cthird0.626 & 0.384 \\
WildSplatter~\cite{fujimura2026wildsplatter} & \csecond14.85 & \csecond0.364 & \csecond0.563 & \cthird0.305 & \cthird0.800 & 0.533 & 0.388 \\
\midrule
Lyra~2.0~\cite{shen2026lyra2} & 13.86 & \cthird0.357 & 0.668 & \cfirst0.261 & \csecond0.801 & \csecond0.646 & \csecond0.505 \\
\midrule
\method & \cfirst15.48 & \cfirst0.382 & \cfirst0.462 & \csecond0.297 & \cfirst0.808 & \cfirst0.662 & \cfirst0.521 \\
\bottomrule
\end{tabular}
\end{table}

\method achieves the best PSNR, SSIM, LPIPS, and VBench scores (Tab.~\ref{tab:wdl}), reducing LPIPS by 18\% relative to WildSplatter. Among methods that use all input photos, it also achieves the lowest MEt3R. 
Single-image Lyra~2.0 achieves a lower MEt3R, but at a considerably worse PSNR (13.86 vs.\ 15.48) and LPIPS (0.668 vs.\ 0.462). We note that our training and test edits come from the same editing models, so this benchmark may favor \method; NeRF-OSR, with its real appearance changes, is therefore the stricter test.

\begin{table*}[t]
\centering
\caption{\textbf{Ablations} on the Wild DL3DV test split. 
We report MEt3R to four decimal places to separate close variants. Ablation (f) uses eight scenes. 
Leak is the fraction of the supporting photos' appearance shift that reaches the video (0: none; 1: full), computed as the ratio of mean Lab shifts on pixels that only the supporting photos observe. $\Delta ab$ is the mean chroma error with respect to ground truth on the same pixels.}

\label{tab:ablation}
\footnotesize
\setlength{\tabcolsep}{1pt}
\begin{minipage}[t]{0.32\linewidth}
\begin{tabular*}{\linewidth}[t]{@{\extracolsep{\fill}}cccccc@{}}
\toprule
Ref. & Sup. & PSNR\up & SSIM\up & LPIPS\down & MEt3R\down \\
\midrule
\xmark & \xmark & 15.04 & 0.363 & 0.484 & 0.2967 \\
\xmark & \cmark & 15.27 & 0.370 & 0.465 & 0.2993 \\
\cmark & \xmark & 15.10 & 0.364 & 0.476 & 0.2991 \\
\midrule
\cmark & \cmark & \textbf{15.48} & \textbf{0.382} & \textbf{0.462} & \textbf{0.2965} \\
\bottomrule
\end{tabular*}
\end{minipage}\hfill
\begin{minipage}[t]{0.32\linewidth}
\begin{tabular*}{\linewidth}[t]{@{\extracolsep{\fill}}lccccc@{}}
\toprule
Setting & Wild & PSNR\up & SSIM\up & LPIPS\down & MEt3R\down \\
\midrule
Base & \na & 13.78 & 0.320 & 0.718 & 0.2977 \\
DL3DV & \xmark & 14.92 & 0.360 & 0.482 & 0.3023 \\
\midrule
\textbf{Ours} & \cmark & \textbf{15.48} & \textbf{0.382} & \textbf{0.462} & \textbf{0.2965} \\
\bottomrule
\end{tabular*}
\end{minipage}\hfill
\begin{minipage}[t]{0.32\linewidth}
\begin{tabular*}{\linewidth}[t]{@{\extracolsep{\fill}}lcccc@{}}
\toprule
Method & PSNR\up & SSIM\up & LPIPS\down & MEt3R\down \\
\midrule
\shortstack[l]{Lyra~2.0\\(Wild DL3DV)} & 14.13 & 0.345 & 0.598 & 0.2993 \\
\midrule
\textbf{Ours} & \textbf{15.48} & \textbf{0.382} & \textbf{0.462} & \textbf{0.2965} \\
\bottomrule
\end{tabular*}
\end{minipage}

\smallskip
\begin{minipage}[t]{0.32\linewidth}
(a) \textbf{Reference and Support projections} (Ref., Sup.) as separate inputs. Without them, their evidence still reaches the model through the Composite projection.
\end{minipage}\hfill
\begin{minipage}[t]{0.32\linewidth}
(b) \textbf{Training data}: fine-tuning on DL3DV without or with wild edits (Wild). Base denotes our architecture without fine-tuning.
\end{minipage}\hfill
\begin{minipage}[t]{0.32\linewidth}
(c) \textbf{Architecture}: Lyra~2.0 trained on Wild DL3DV, with its spatial memory seeded with all photos, compared with ours.
\end{minipage}

\vspace{4pt}
\begin{minipage}[t]{0.32\linewidth}
\begin{tabular*}{\linewidth}[t]{@{\extracolsep{\fill}}ccccc@{}}
\toprule
Retrieved & PSNR\up & SSIM\up & LPIPS\down & MEt3R\down \\
\midrule
\xmark & 14.70 & 0.360 & 0.527 & 0.2983 \\
\midrule
\cmark & \textbf{15.48} & \textbf{0.382} & \textbf{0.462} & \textbf{0.2965} \\
\bottomrule
\end{tabular*}
\end{minipage}\hfill
\begin{minipage}[t]{0.32\linewidth}
\begin{tabular*}{\linewidth}[t]{@{\extracolsep{\fill}}ccccc@{}}
\toprule
Comp. & PSNR\up & SSIM\up & LPIPS\down & MEt3R\down \\
\midrule
\xmark & 14.71 & 0.355 & 0.474 & 0.3034 \\
\midrule
\cmark & \textbf{15.48} & \textbf{0.382} & \textbf{0.462} & \textbf{0.2965} \\
\bottomrule
\end{tabular*}
\end{minipage}\hfill
\begin{minipage}[t]{0.32\linewidth}
\begin{tabular*}{\linewidth}[t]{@{\extracolsep{\fill}}cccc@{}}
\toprule
Source & Leak\down & $\Delta ab$\down & LPIPS\down \\
\midrule
\xmark & 0.294 & 10.73 & 0.592 \\
\midrule
\cmark & \textbf{0.221} & \textbf{8.46} & \textbf{0.573} \\
\bottomrule
\end{tabular*}
\end{minipage}

\smallskip
\begin{minipage}[t]{0.32\linewidth}
(d) \textbf{Supporting-photo retrieval} into memory (Retrieved). In both settings, the Support projection uses all supporting photos.
\end{minipage}\hfill
\begin{minipage}[t]{0.32\linewidth}
(e) \textbf{Composition}: without it (Comp.~\xmark), the Composite projection is the raw Last-frame projection.
\end{minipage}\hfill
\begin{minipage}[t]{0.32\linewidth}
(f) \textbf{Source map and tags} (Source), averaged over supporting photos graded to night and deep night.
\end{minipage}
\end{table*}

\subsection{Ablation Studies}
\label{sec:ablations}
We next ablate the components of \method on the Wild DL3DV test split (Tab.~\ref{tab:ablation}). For a fair comparison, we fine-tune every trained variant for 500 iterations on the same training scenes as the full model.

\topic{Photographic conditioning.} 
We first ask whether the model benefits from seeing the photos directly. 
We find that providing the Reference and Support projections as separate inputs improves fidelity, even though their evidence already enters the Composite projection (Tab.~\ref{tab:ablation}(a)); removing both causes the largest drop in PSNR, SSIM, and LPIPS. Likewise, retrieving supporting photos into memory improves every metric (Tab.~\ref{tab:ablation}(d)), and so does filling the holes of the Last-frame projection (Tab.~\ref{tab:ablation}(e)).

\topic{Training and architecture.} 
We next separate the contributions of our training data and our architecture. Training with wild edits improves all four metrics over training on unedited DL3DV (Tab.~\ref{tab:ablation}(b)). 
To isolate the architecture, we train Lyra~2.0 on Wild DL3DV with a photo-seeded cache, so that it uses the same data and cache as \method. This baseline still trails \method on every metric (Tab.~\ref{tab:ablation}(c)), so we attribute the remaining gap to our conditioning design: separate projections, composition, and source cues.

\topic{Source cues under appearance conflicts.} 
On the full Wild DL3DV test split, removing the source map and tags changes the metrics only slightly (see the supplementary material). 
We design the cues, however, for a harder case: the supporting photos strongly contradict the reference, and the video depends on content that only they observe. 
To test this case, we select, before generating any videos, the eight test scenes whose trajectories rely most on supporting-only content. 
We then grade their supporting photos to night or deep night while keeping the reference and ground truth in daylight. 
Without the cues, more of the night appearance leaks into the video, and both chroma error and LPIPS increase (Tab.~\ref{tab:ablation}(f)). 
Under the night grade, LPIPS increases in all eight scenes.

\FloatBarrier

\begin{figure}[t]
\centering
\includegraphics[width=\linewidth]{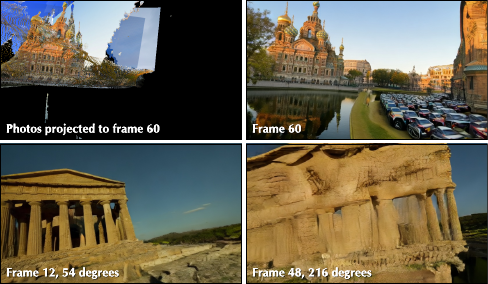}
\caption{\textbf{Failure cases.} In regions that no photo covers, \method invents content (top). Camera motion far more aggressive than in training makes the structure collapse (bottom).}
\label{fig:failures}
\end{figure}

\section{Limitations}
\label{sec:limits}
We identify three limitations of \method. 
First, where no photo observes the scene, \method must rely entirely on its learned generative prior, so it can produce plausible but incorrect geometry or scene content (Fig.~\ref{fig:failures}, top). 
Second, although the model supports long trajectories, aggressive camera motion far beyond the training range can distort the geometry and make the structure collapse (Fig.~\ref{fig:failures}, bottom). 
Third, generation remains computationally expensive: rendering a 241-frame video takes about 18 minutes on one H200 GPU, whereas feed-forward reconstruction takes seconds. 
This cost limits interactive exploration and motivates future work on faster inference.

\section{Conclusion}
\label{sec:conclusion}
We have presented \method, a method that turns a reference photo and a few supporting photos of a place, taken by different people under different conditions, into a long flythrough. 
Our key idea is to give each observation a distinct role: we feed the photos to a video world model as separate projections and source-tagged memory entries, and we mark the source of each conditioning region with a source map. 
To teach the model these roles, we train on multiview captures whose supporting photos we edit to vary like Internet photos, so that the model takes scene content from all photos and appearance only from the reference. 
As a result, \method produces flythroughs that remain faithful to the place over long paths and full orbits. We hope this work brings virtual visits closer for places with few online photos.
{
    \small
    \bibliographystyle{ieeenat_fullname}
    \bibliography{main}
}


\end{document}